\documentclass[journal]{IEEEtran}
\usepackage{float} 

\usepackage{blindtext}
\usepackage{amsmath, amssymb, amsthm} 
\usepackage[dvipsnames]{xcolor}
\usepackage{hyperref}

\usepackage{color, soul} % for hl
\usepackage{comment}
\usepackage{todonotes}

\usepackage{wrapfig}
\usepackage{siunitx}
\usepackage{bm}

\usepackage[utf8]{inputenc} % allow utf-8 input
\usepackage[T1]{fontenc}    % use 8-bit T1 fonts

\usepackage{hyperref}       % hyperlinks
\usepackage{url}            % simple URL typesetting
\usepackage{booktabs}       % professional-quality tables
\usepackage{amsfonts}       % blackboard math symbols
\usepackage{amssymb,amsmath}
\usepackage{nicefrac}       % compact symbols for 1/2, etc.
\usepackage{microtype}      % microtypography
\usepackage{makeidx}
\usepackage{graphicx} 
\usepackage{subcaption}  % subfigure environment
\usepackage[]{algorithm2e}
\usepackage[noadjust]{cite}
\usepackage{balance}
\usepackage{stfloats}

\begin{document}
\bstctlcite{IEEEexample:BSTcontrol}
%% Front Matter
%%
% Regular title as in the article class.
%

\title{Reservoir Computing with Circulant Matrices}

\author{Kenny Schlegel, Jari Beysen, E. Paxon Frady,  Amy Loutfi, Evgeny Osipov, \\ Dmitri A. Rachkovskij, Friedrich T. Sommer, Stefan Streif, Christopher J. Kymn, Denis Kleyko \\
\thanks{KS was supported by the European Social Fund Plus and by tax revenue on the basis of the budget adopted by the Saxon State Parliament within the project FLORA (Grant No. 100806006).
JB and DK were supported by the Swedish Research Council (Grant No. 2025-05421).
AL and DK were supported by Knut and Alice Wallenberg Foundation under the Wallenberg Scholars program (Grant No. KAW2023.0327).
EO and DR were supported by the Swedish Research Council (Grant No. 2022-04657). EO was supported by the Swedish Strategic Research Foundation (Grant No. SM24-003) and the Swedish Foundation for International Cooperation in Research and Higher Education (Grant No. MG2020-8842). 
FTS was supported by NSF NIH (Grant No. R01-EB026955) and by an Unconventional AI grant.
CJK was supported by the Howard Hughes Medical Institute.
DK was supported by the Swedish Strategic Research Foundation (Grant No. FFL24-0111) and the AFOSR (Grant No. FA8655-25-1-7007).
The authors gratefully acknowledge the computing time made available to them on the high-performance computer at the NHR Center of TU Dresden. This center is jointly supported by the Federal Ministry of Research, Technology and Space of Germany and the state governments participating in the NHR (\href{www.nhr-verein.de/unsere-partner}{www.nhr-verein.de/unsere-partner}).
}
\thanks{K. Schlegel and S. Streif are with the Faculty of Electrical Engineering and Information Technology, Chemnitz University of Technology, 09126 Chemnitz, Germany (\mbox{e-mails}: \{name.surname\}@etit.tu-chemnitz.de).}
\thanks{J. Beysen, A. Loutfi, and D. Kleyko are with the AI, Robotics and Cybersecurity Center (ARC) and the Department of Computer Science, Örebro University, 70281 Örebro, Sweden. A. Loutfi is also with the Department of Science and Technology, Linköping University, 58183 Linköping, Sweden; D. Kleyko is also with the Intelligent Systems Lab, RISE Research Institutes of Sweden, 16440 Kista, Sweden (\mbox{e-mails}: \{name.surname\}@oru.se).}
\thanks{E. P. Frady is with the Neuromorphic Computing Lab, Intel, Santa Clara, CA 95054, USA (\mbox{e-mail}: \mbox{e.paxon.frady@intel.com}).}
\thanks{E. Osipov and D. A. Rachkovskij are with the Department of Computer Science, Electrical and Space Engineering, Luleå University of Technology, 97187 Luleå, Sweden. D. A. Rachkovskij is also with the Institute of Information Technologies and Systems, 03187 Kyiv, Ukraine (\mbox{e-mails}: \{name.surname\}@ltu.se).}
\thanks{F. T. Sommer is with the Redwood Center for Theoretical Neuroscience, University of California, Berkeley, CA 94720, USA  and also with the Neuromorphic Computing Lab, Intel, Santa Clara, CA 95054, USA (\mbox{e-mail}: \mbox{fsommer@berkeley.edu}). }
\thanks{C. J. Kymn is with Howard Hughes Medical Institute, Ashburn, VA 20147, USA (\mbox{e-mail}: \mbox{kymnc@janelia.hhmi.org})}
}

\markboth{}
{Surname \MakeLowercase{\textit{et al.}}: XXX}

\maketitle

\begin{abstract}
Randomized recurrent neural networks can provide intelligent systems with a reservoir through which short-term memories can be stored and retrieved. Typically, these networks rely on unstructured random recurrent connectivity, and theoretical analysis illustrates that such connectivity creates nearly orthogonal coding slots for each sample of a streaming input. Random recurrent matrices provide limited control to tune reservoir states to match the frequencies of input signals of interest. Through an updated theoretical understanding of reservoir network coding principles, we propose a simple approach that constructs a ``fractional'' circulant matrix (based on \textit{fractional power encoding}) for the recurrent matrix. A single length scale hyperparameter controls the transition rate between reservoir ``coding slots'' over time. The reservoir network continuously interpolates and can be tuned between nearly time-invariant and rapidly changing representations. In addition, the circulant recurrent matrix can be decomposed by the fast Fourier transform -- computing the recurrent update with $\mathcal{O}(N\log N)$ complexity and storing only one parameter per each of $N$ reservoir neurons. We perform empirical memory capacity analysis of linear reservoir networks, and show how tuning the length scale controlling temporal correlations between reservoir states increases the memory capacity for band-limited input by $50\%$ compared with the standard random orthonormal matrix. On $128$ datasets from the UCR Time Series Classification Archive, we also show that the proposed approach improves the classification accuracy of reservoir networks and the best average rank is achieved by jointly tuning decay and length scale together with other hyperparameters.
\end{abstract}

\section{Introduction}
Reservoir computing (RC) is a framework for processing sequential data and modeling dynamical systems~\cite{buonomano1995temporal,Maass2002,JaegerEcho2001} with randomized recurrent neural networks. 
Typically, a discrete-time input signal is streamed into a large recurrent neural network through a projection matrix. The input produces ripples of neural activity that propagate over time, thereby keeping them in memory. In RC, the recurrent weights are fixed and only the readout weights are trained to learn an output target function. This makes RC computationally efficient for modeling complex temporal dependencies~\cite{gilpin_model_2023} from streaming input data. The performance of RC depends strongly on the reservoir dynamics, determined by the fixed recurrent weight matrix and several hyperparameters.
For instance, it is required for reservoir networks to have the ``echo-state'' property~\cite{JaegerEcho2001, ESNtut12}, ensuring that the reservoir forgets its initial conditions, such that its state is determined by the input history. Beyond this requirement, the usefulness of the reservoir depends on its ability to retain and distinguish information from past inputs.

Usually, the entries of the recurrent matrix are random. Generally, i.i.d. samples from a Gaussian followed by normalization of the spectral radius is sufficient to produce a recurrent matrix with the echo-state property. 
However, this connectivity provides limited control over how the reservoir represents time-series information. Conventionally, the decay time-constant of reservoir dynamics is tuned by either leaky neurons~\cite{jaeger2007optimization} or through non-linear activation functions~\cite{Frady17}.
In this brief, we demonstrate and motivate an alternative hyperparameter that modifies the structure of the recurrent matrix and tunes the mixing properties of the reservoir. 
In essence, this hyperparameter tunes the rate of change of the reservoir state without modifying the leakage hyperparameter or nonlinearity.
We illustrate how this hyperparameter can be used to tune and optimize reservoir networks and improve performance on a collection of time-series benchmarks.
%that modifying the structure of the recurrent matrix by using a structured random matrix provides additional control over the timescale and improves the performance of RC.

\begin{figure}[t]%[!ht]%[t!]
\centering
\includegraphics[width=1.0\columnwidth]{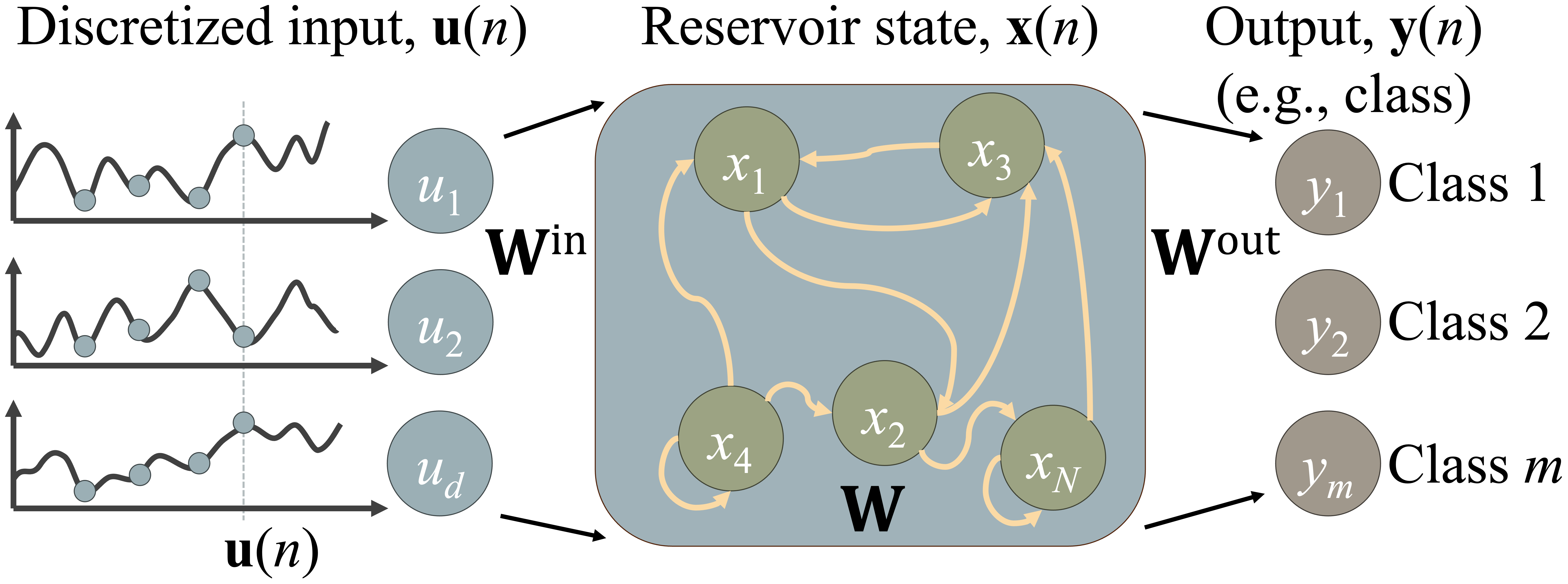}
\caption{Diagram of an echo state network, a standard RC architecture. Random i.i.d. recurrent weights in $\mathbf{W}$ do not preserve similarity of nearby time steps whereas the proposed circulant RC approach allows controlling the similarity.
}
\label{fig:esn}
\vspace{-0.3cm}
\end{figure}

In particular, instead of a random recurrent matrix we propose using a randomized ``fractional'' circulant matrix in reservoir networks, Fig.~\ref{fig:esn}. 
This proposal builds on ``fractional power encoding''~\cite{PlateRecurrent1992,komer2019neural,frady2022computing}, a method from hyperdimensional computing \cite{KleykoSurveyVSA2021Part1,KleykoSurveyVSA2021Part2} for representing continuous manifolds.
For RC, we can use fractional power encoding to construct a circulant matrix whose mixing properties are controlled by an additional \textit{length scale} hyperparameter, $\beta$. 
This hyperparameter determines how quickly neighboring reservoir coding slots transition and can thus tune the reservoir's mixing properties. 
Also, the length scale hyperparameter allows for a continuous transition between a time-invariant reservoir with no mixing, and a rapidly mixed time-varying representation. 
For small length scales, consecutive reservoir states remain more correlated, whereas larger length scales lead to faster changes during the reservoir updates, mimicking the reservoir dynamics with the random recurrent matrix. 
Eventually, the reservoir length scale is reduced below the Nyquist sampling frequency and every time step then becomes approximately decorrelated.
Thus, the proposed \textit{circulant RC} approach provides a new mechanism for controlling the reservoir dynamics, complementary to the commonly used decay time-constant. This method only alters the structure of the recurrent matrix and leaves the standard reservoir update dynamics unchanged (see Eq.~(\ref{eq:esnres})).

The main contributions of this brief are:
1) A circulant RC approach, which uses randomized circulant matrices with a length scale hyperparameter $\beta$ that controls the similarity between nearby reservoir states (Section~\ref{sec:circ_rc}); 
2) A demonstration that tuning $\beta$ can substantially improve memory capacity for band-limited input compared with RC with random matrices (Section~\ref{sec:mc});
3) An evaluation of circulant RC on 128 datasets from UCR Time Series Classification Archive~\cite{Dau2019}. We report improved classification accuracy over RC with random matrices, both with and without leakage, with the best performance obtained through joint hyperparameter optimization (Section~\ref{sec:time:series}).

\section{Related work}

The structure of the recurrent matrix plays an important role in RC. Previous studies have shown that simple cyclic connections can provide efficient alternatives to random matrices~\cite{RodanMinESN2011,KleykointESN2022}. A connection between RC and recurrent kernels through random feature representations has been further established in~\cite{dong2020reservoir}, which introduced structured reservoir connectivity based on randomized Hadamard transforms. Related approaches exploit frequency-domain representations to model temporal dependencies. Fourier Recurrent Units use Fourier basis functions to summarize past hidden states~\cite{zhang2018learning}, while ParalESN uses complex diagonal recurrent connections to enable parallel reservoir computations~\cite{pinna_paralesn_2026}. More closely related to this brief, FRESCO also exploits circulant recurrent matrices but performs reservoir computations entirely in the frequency domain, primarily focusing on computational efficiency~\cite{schertler2026frequency}. In contrast, the proposed approach retains the standard reservoir update (cf. Eq.~(\ref{eq:esnres})) and constructs a circulant recurrent matrix using fractional power encoding~\cite{PlateRecurrent1992,komer2019neural,frady2022computing}, providing a simple mechanism for controlling temporal correlations between reservoir states (Section~\ref{sec:circ_rc:constr}).

\section{Methods}
\subsection{Reservoir computing: Echo states networks}
\label{sect:esn}

We begin by briefly reviewing the principles of echo state networks~\cite{ESNtut12}, one of the most widely used RC architectures~\cite{yan2024emerging}. 
As illustrated in Fig.~\ref{fig:esn}, it consists of three main components: an input projection, a recurrent reservoir layer, and an output layer with readout weights.
The input projection is defined by a fixed matrix $\mathbf{W}^{\mathrm{in}}$, which maps the $d$-dimensional input at time step $n$, $\mathbf{u}(n)$ to a reservoir of $N$ neurons.
Within the reservoir, the neurons are recurrently interconnected according to a fixed recurrent matrix, $\mathbf{W}$.
Both $\mathbf{W}^{\mathrm{in}}$ and $\mathbf{W}$ are typically initialized randomly and remain unchanged during training.
The time-dependent activity of the reservoir is represented by the state vector $\mathbf{x}(n)$.
A trainable readout matrix $\mathbf{W}^{\mathrm{out}}$ maps this state to the $m$-dimensional network output $\mathbf{y}(n)=\mathbf{W}^{\mathrm{out}}\mathbf{x}(n)$, where $m$ can be, e.g., the number of classes.
Thus, in contrast to fully-trainable recurrent neural networks, training reservoir networks only requires learning the readout weights, while the input and recurrent weights remain fixed.

The discrete-time evolution of the reservoir state is described by the leaky-integrator update equation:
\begin{equation}
%\mathbf{x}(n)=(1-\alpha)\mathbf{x}(n-1)+\alpha\tanh\left(\rho\mathbf{W}\mathbf{x}(n-1)+\gamma\mathbf{W}^{\mathrm{in}}\mathbf{u}(n)\right).
\resizebox{0.9\columnwidth}{!}{$\displaystyle
\mathbf{x}(n)=(1-\alpha)\mathbf{x}(n-1)+\alpha\tanh\left(\rho\mathbf{W}\mathbf{x}(n-1)+\gamma\mathbf{W}^{\mathrm{in}}\mathbf{u}(n)\right)
$}.
\label{eq:esnres}
\end{equation}
Here, $\tanh$ is applied entry-wise and serves as the nonlinear activation function of the reservoir neurons.

The reservoir dynamics are controlled by three hyperparameters. 
The leakage, $\alpha$, determines the relative contributions of the previous reservoir state and the newly computed nonlinear response, and is commonly interpreted as controlling the timescale of the reservoir dynamics~\cite{jaeger2007optimization}.
The input scaling factor, $\gamma$, determines the strength of the external input, whereas $\rho$ controls the strength of recurrent feedback within the reservoir.
Specific choices of these hyperparameters yield simplified forms of Eq.~(\ref{eq:esnres}), in which certain  contributions to the state update are eliminated.
In the experiments, we consider reservoirs with and without leakage ($\alpha=1$).

Another important aspect of the design is the choice of the recurrent matrix $\mathbf{W} \in  \mathbb{R}^{N \times N}$. 
A standard approach is to generate a random matrix with i.i.d.\ entries drawn from a standard normal distribution and normalize it by its spectral radius, i.e., the largest absolute eigenvalue. An alternative is a random orthonormal matrix, whose eigenvalues all lie on the unit circle. We use the random orthonormal matrix as the baseline in the time series classification experiments (Section~\ref{sec:time:series}) and both random matrices in the memory capacity analysis (Section~\ref{sec:mc}).
This normalization yields a matrix with unit spectral radius, allowing the effective strength of recurrent feedback to be controlled by $\rho$.
\looseness=-1 Choosing $\rho<1$ ensures that the effective recurrent matrix $\rho\mathbf{W}$ has a spectral radius below unity so that the reservoir state depends only on the history of the input signal. In this brief, we propose an alternative construction of $\mathbf{W}$ based on randomized circulant matrices obtained using fractional power encoding, as described in the following section.

\subsection{Fractional power encoding}

Next, we define and motivate \textit{fractional power encoding}, a method used in hyperdimensional computing to encode similarity between real-valued scalars~\cite{komer2019neural,frady2022computing}. We can use a variant of this method to control the properties of the recurrent matrix in circulant RC. Fractional power encoding is a generalization of the fractional power vector by Plate~\cite{PlateRecurrent1992, Plate1994}. This method proceeds by selecting a base vector $\mathbf{w} \in \mathbb{R}^N$, then defining a mapping to the natural numbers:
\[
    \mathbf{w}(n) :=
     \underbrace{\mathbf{w} \circledast \dots \circledast \mathbf{w}}_{n \ \text{times}},
\]
\noindent 
where $\circledast$ denotes circular convolution. 
We can also express this equation in the Fourier domain:

\begin{align}
     \underbrace{\mathbf{w} \circledast \dots \circledast \mathbf{w}}_{n \ \text{times}} &= \text{IFFT}[\underbrace{{\text{FFT}[\mathbf{w}]\odot \dots \odot \text{FFT}[\mathbf{w}]}}_{n \ \text{times}}] \\
     &= \text{IFFT}[a_1^ne^{\mathrm{i}\omega_1n}, a_2^ne^{\mathrm{i}\omega_2 n}, \dots, a_N^n e^{\mathrm{i} \omega_n n}]
    \label{fpe_definition}
\end{align}
\noindent where the values of $\{a_i\}$ and $\{\omega_i\}$ are induced by $\text{FFT}[\mathbf{w}]$. This equivalence gives a convenient way of \textit{defining} $\mathbf{w}$, in which we are free to choose the values for each $a_i$ and $\omega_i$. We set $a_i = 1  \ \forall i$ and draw $\omega_i$ i.i.d. from a distribution $p(\omega)$. 
%uniform 

Note that the RHS of Eq.~(\ref{fpe_definition}) can be generalized beyond integers to \textit{any} $n \in \mathbb{R}$. The resulting inner product approximates a shift-invariant or stationary kernel~\cite{frady2022computing}: 
\[
   \langle \mathbf{w}(x_1), \mathbf{w}(x_2) \rangle = \frac{1}{N}\sum_{i=1}^N e^{\mathrm{i} \omega_i (x_1-x_2)} \xrightarrow[N \to \infty]{} K(x_1-x_2),
\]
\noindent
where $K(x_1 - x_2)$ is related to $p(\omega)$ by a Fourier transform, per Bochner's theorem \cite{RahimiRecht2007}. Thus, the inner products compute a nonlinear similarity kernel between data points, and the kernel shape is determined by the distribution of random variables used in the fractional power encoding method (see Section~\ref{sec:circ_rc:constr}).

\begin{figure}[t]
    \centering
    \includegraphics[width=\linewidth]{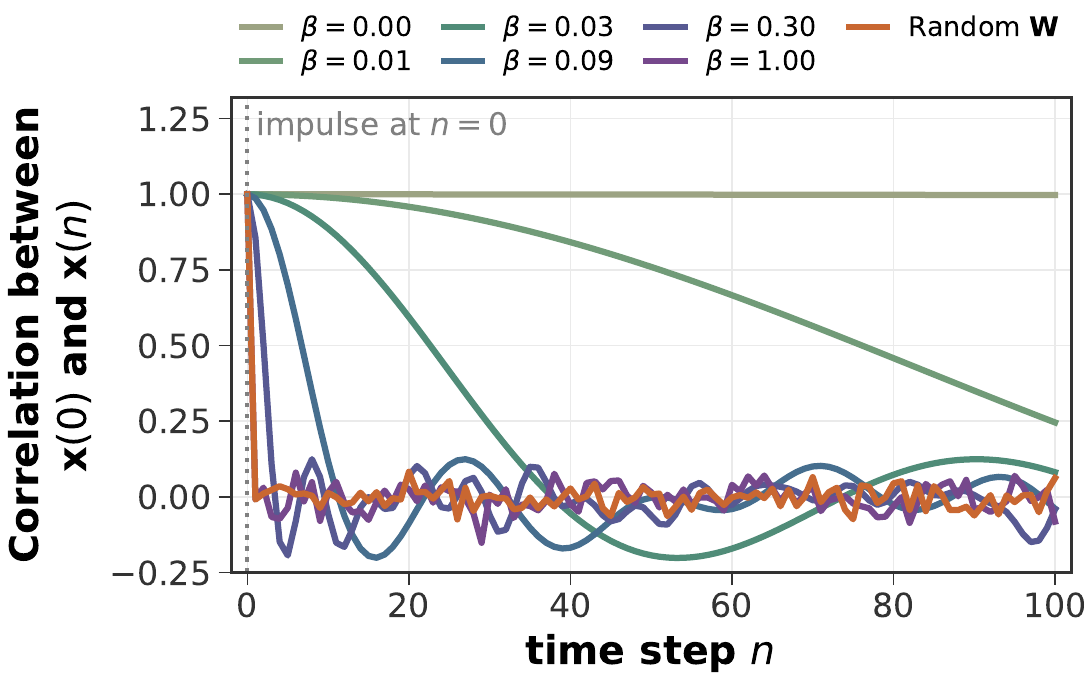}
  \caption{Circulant $\mathbf{W}$ over the length scale $\beta$: Pearson correlation between the reservoir state $\mathbf{x}(0)$ after an impulse at $n=0$ and the subsequent states $\mathbf{x}(n)$ (no further input). For a random $\mathbf{W}$, the correlation drops to chance level after one step; for the circulant $\mathbf{W}$, $\beta$ controls temporal correlation, from none ($\beta=0$) to that of the random matrix ($\beta=1$).}
  \label{fig:similarity_kernel_bandwidth}
\end{figure}

\section{Circulant Reservoir Computing}
\label{sec:circ_rc}

\subsection{Circulant matrix for fractional power encoding}
\label{sec:circ_rc:constr}
For the circulant matrix, we choose $p(\omega)$ to be uniform in $[-\pi,\pi]$ and scale the angular frequencies by the length scale $\beta\ge 0$, i.e., $z_i(\beta)=e^{\mathrm{i}\beta\omega_i}$. To obtain a real-valued base vector $\mathbf{w}=\mathrm{IFFT}(\mathbf{z}(\beta))$~\cite{schlegel2026real}, only $\omega_1,\dots,\omega_{N/2-1}$ are drawn, the remaining ones follow conjugate symmetry, $\omega_{N-i}=-\omega_i$, and the DC and Nyquist components are set to zero, $\omega_0=\omega_{N/2}=0$. This vector uniquely determines a circulant matrix $\mathbf{C}$ with entries $C_{ij}=w_{(i-j)\bmod N}$, such that multiplication by $\mathbf{C}$ is equivalent to circulant convolution with $\mathbf{w}$. Moreover, successive applications of $\mathbf{C}$ correspond to fractional power encoding, since $\mathbf{C}^{n}\mathbf{v}=\mathbf{w}(n)\circledast\mathbf{v}$ and thus $\mathbf{w}(n) = \mathbf{C}^{n-1}\mathbf{w}$~\cite{voelker2021simulating}. This equivalence allows the similarity relationships of fractional power encoding to be reproduced using the circulant matrix $\mathbf{C}$.
%, which is scaled by the spectral radius $\rho$.

To make the role of the circulant recurrent matrix explicit, we roll out Eq.~(\ref{eq:esnres}) under a linear reservoir (without $\tanh$) and without leakage ($\alpha=1$), with $\mathbf{W}=\mathbf{C}$. The update then reduces to: $\mathbf{x}(n) = \rho\,\mathbf{C}\,\mathbf{x}(n-1) + \gamma\mathbf{W}^{\mathrm{in}}\mathbf{u}(n)$, and three successive iterations starting from $\mathbf{x}(0)=\mathbf{0}$ yield
\begin{equation}
\resizebox{0.9\columnwidth}{!}{$\displaystyle
\begin{aligned}
\mathbf{x}(1) &= \gamma\mathbf{W}^{\mathrm{in}}\mathbf{u}(1),\\
\mathbf{x}(2) &= \rho\,\mathbf{C}\,\gamma\mathbf{W}^{\mathrm{in}}\mathbf{u}(1) + \gamma\mathbf{W}^{\mathrm{in}}\mathbf{u}(2),\\
\mathbf{x}(3) &= \rho^{2}\mathbf{C}^{2}\,\gamma\mathbf{W}^{\mathrm{in}}\mathbf{u}(1) + \rho\,\mathbf{C}\,\gamma\mathbf{W}^{\mathrm{in}}\mathbf{u}(2) + \gamma\mathbf{W}^{\mathrm{in}}\mathbf{u}(3).
\end{aligned}
$}
\label{eq:unrolled_circ}
\end{equation}
The contribution of an input that arrived $k$ steps in the past is premultiplied by $\mathbf{C}^{k}$. Since $\mathbf{C}^{k}\mathbf{v}=\mathbf{w}(k)\circledast\mathbf{v}$, this contribution is circularly convolved with the $k$-th fractional power $\mathbf{w}(k)$ of the base vector (cf.\ Eq.~(\ref{fpe_definition})). The elapsed time since each input is thus directly encoded via fractional power encoding of the base vector.

\subsection{Role of the length scale}

The angular frequency distribution of $\mathbf{z}(\beta)$ induces the similarity kernel: uniform yields a sinc kernel and Gaussian results in a Gaussian kernel~\cite{frady2022computing}. For linear reservoirs in Eq.~(\ref{eq:esnres}) evolving the reservoir for $k$ time steps implies applying $\mathbf{W}$ $k$ times. When $\mathbf{W} = \mathbf{C}$, the similarity at a lag of $k$ time steps is given by the kernel evaluated at $k\beta$. Hence $\beta=0$ gives $\mathbf{C}=\mathbf{I}$, a small $\beta$ keeps reservoir states similar across many time steps, and $\beta\geq 1$ approaches the behavior of an unstructured random recurrent matrix. Fig.~\ref{fig:similarity_kernel_bandwidth} illustrates these regimes by injecting an impulse input ($\mathbf{u}(0)=1/\sqrt{N}$) into a reservoir with $N=1000$ ($\tanh$, $\alpha=\rho=\gamma=1$). For a random matrix, the similarity to the initial reservoir state drops to the chance level after one step, whereas for the circulant matrix, $\beta$ sets how fast it decays.

\subsection{Dynamics and implementation}

The reservoir update follows Eq.~(\ref{eq:esnres}) with $\mathbf{W} = \mathbf{C}$ and a Gaussian input projection $\mathbf{W}^{\mathrm{in}}$ scaled by $\gamma$; the hyperparameters are $\alpha$, $\rho$, $\gamma$, and $\beta$.
Since the Fourier transform diagonalizes $\mathbf{C}$, $\mathbf{C}\mathbf{x}(n-1)=\mathrm{IFFT}(\mathrm{FFT}(\mathbf{x}(n-1))\odot\mathbf{z}(\beta))$ costs $\mathcal{O}(N\log N)$, and it is sufficient to store the base vector instead of $\mathbf{C}$, as explored in~\cite{schertler2026frequency}.

\begin{figure*}[!t]
  \centering
  \begin{subfigure}[b]{0.32\textwidth}
    \centering
    \includegraphics[width=\linewidth]{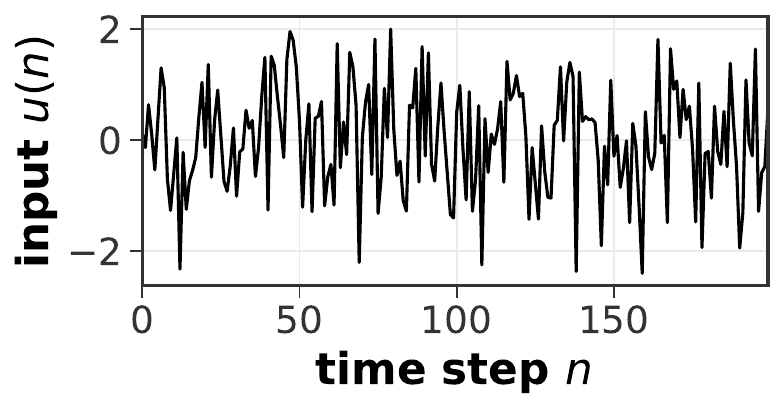}
    \caption{i.i.d.\ Gaussian input}
    \label{fig:mc_input_iid}
  \end{subfigure}
  \hfill
  \begin{subfigure}[b]{0.32\textwidth}
    \centering
    \includegraphics[width=\linewidth]{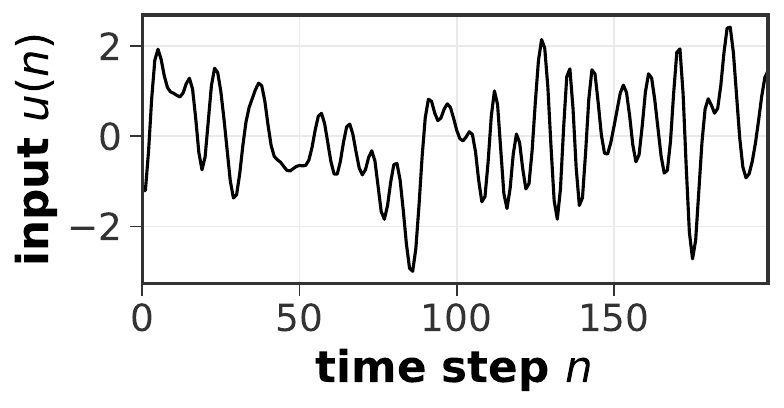}
    \caption{Band-limited input}
    \label{fig:mc_input_bl}
  \end{subfigure}
  \hfill
  \begin{subfigure}[b]{0.32\textwidth}
    \centering
    \includegraphics[width=\linewidth]{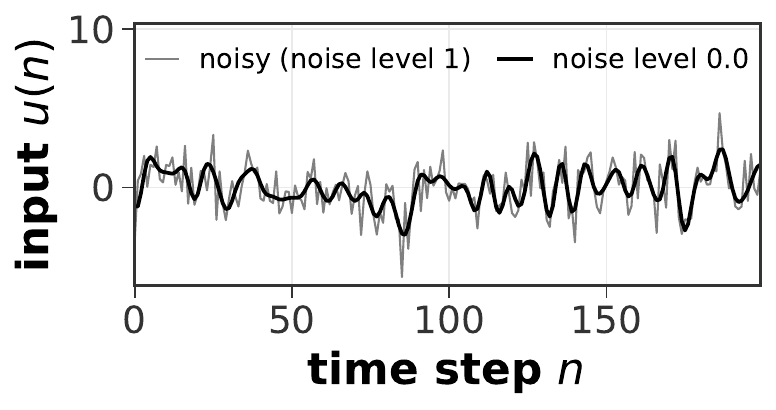}
    \caption{Band-limited input with noise}
    \label{fig:mc_input_noise}
  \end{subfigure}
  \\[0.6em]
  \begin{subfigure}[b]{0.32\textwidth}
    \centering
    \includegraphics[width=\linewidth]{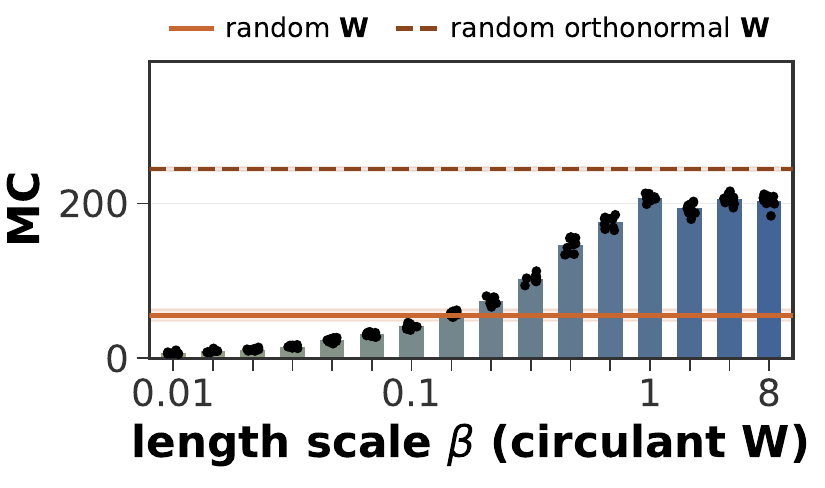}
    \caption{MC, i.i.d.\ input}
    \label{fig:mc_iid}
  \end{subfigure}
  \hfill
  \begin{subfigure}[b]{0.32\textwidth}
    \centering
    \includegraphics[width=\linewidth]{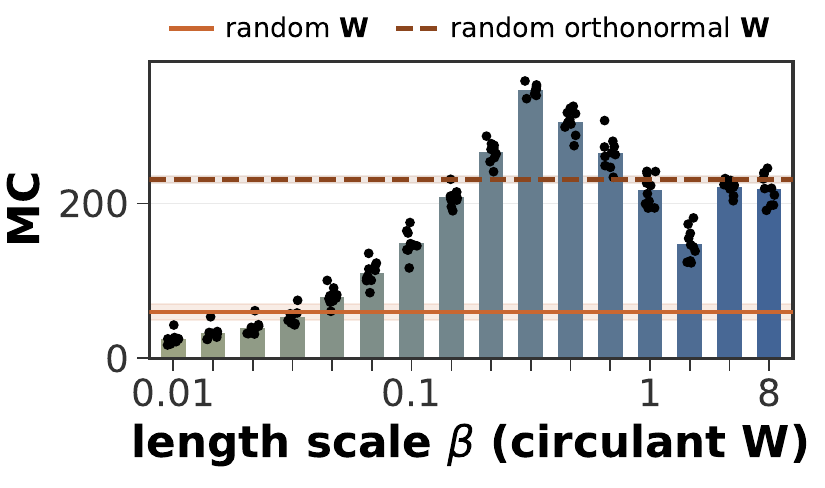}
    \caption{MC, band-limited input}
    \label{fig:mc_bl}
  \end{subfigure}
  \hfill
  \begin{subfigure}[b]{0.32\textwidth}
    \centering
    \includegraphics[width=\linewidth]{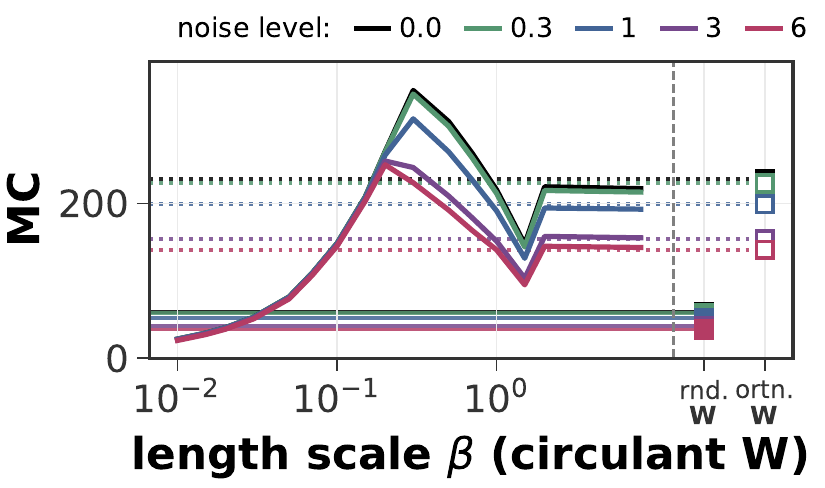}
    \caption{MC, band-limited input with noise}
    \label{fig:mc_noise}
  \end{subfigure}
  \caption{Memory capacity (MC) of linear reservoirs ($N=256$, $\rho=0.98$). Top: example inputs (first $200$ of $5000$ steps); in (c), the band-limited input (black) and the same input with high-frequency noise at level $1$ (gray), which drives the reservoir; the noise level is the noise standard deviation relative to that of the signal.
  Bottom: (d), (e) total MC of circulant $\mathbf{W}$ over the length scale $\beta$ (bars: mean over ten initializations, dots: individual initializations); horizontal lines: random $\mathbf{W}$ with standard normal entries (solid) and random orthonormal $\mathbf{W}$ (dashed), mean $\pm$ std.
  (f) Mean MC over $\beta$ for the noisy band-limited input at noise levels $0.0$ (black), $0.3$, $1$, $3$, and $6$; squares right of the dashed line: random (filled) and random orthonormal (open) $\mathbf{W}$ for the same input, with thin lines extending them over the $\beta$ range.}
  \label{fig:mc}
\end{figure*}
 
\section{Memory Capacity Analysis}
\label{sec:mc}

To investigate how the length scale $\beta$ affects the memory of the reservoir, we evaluate the short-term memory capacity (MC) as formulated in~\cite{JaegerMemory2002}. 

\paragraph*{Setup} 
We use linear reservoirs, which isolate the effect of $\mathbf{W}$ from the activation function, with $N=256$, $\rho=0.98$, $\alpha=1$, and input scale $\gamma=1/\sqrt{N}$. We compare circulant RC with $16$ length scales between $\beta=0.01$ and $\beta=8$, each with its own randomly sampled base vector, against two random recurrent matrices scaled to the spectral radius $\rho$: a random matrix with i.i.d.\ standard Gaussian entries, as commonly used in RC, and a random orthonormal matrix. The input consists of $5000$ time steps and is either i.i.d.\ Gaussian noise with unit variance or band-limited noise. Band-limited noise is obtained by filtering white noise with a low-pass filter with a cutoff frequency of $30\%$ of the Nyquist frequency.
 
For each delay $\tau=1,\ldots,T_{\max}=500$, the readout trained by the ridge regression reconstructs $u(n-\tau)$ from the current reservoir state $\mathbf{x}(n)$. The readout is trained on the first $80\%$ of the sequence, and the memory capacity is computed on the remaining $20\%$ as
%\begin{equation}
$\mathrm{MC}=\sum_{\tau=1}^{T_{\max}} r_\tau^2$,
%\label{eq:mc}
%\end{equation}
\looseness=-1 where $r_\tau^2$ denotes the squared correlation between the delayed input and its reconstruction. Evaluating $r_\tau^2$ on held-out data avoids the positive bias of in-sample estimates of the MC for finite sequences~\cite{ballarin2024memory}. We report results over ten independent initializations.

 \paragraph*{Results}
For i.i.d.\ input (Fig.~\ref{fig:mc_iid}), the MC of circulant RC increases with $\beta$, from at most $40.9$ for $\beta\le0.1$ to $207.1\pm4.5$ at $\beta=1$, and approaches that of the orthonormal matrix ($244.6\pm3.0$). The random matrix with standard normal entries reaches only $55.3\pm7.6$: even with its spectral radius normalized to $\rho$, most of its eigenvalues have a magnitude below $\rho$, unlike those of the orthonormal and circulant matrices.

For the band-limited input (Fig.~\ref{fig:mc_bl}), an intermediate length scale is optimal: at $\beta=0.3$, circulant RC reaches $346.1\pm6.9$, i.e., $50\%$ more than the orthonormal matrix ($231.1\pm4.2$) and about six times more than the standard normal one ($59.4\pm10.5$); for correlated input, the MC can exceed $N$. For $\beta=0.3$, the optimal length scale matches the signal band (cutoff at $30\%$ of the Nyquist frequency). Smaller and larger length scales reduce the MC.
Thus, $\beta$ allows tuning the reservoir to the input's temporal structure, providing a possible explanation for the improvements on the UCR Time Series Classification Archive below.

\paragraph*{Robustness to input noise}
We add high-frequency noise (white noise above $20\%$ of the Nyquist frequency, i.e., partly overlapping with the signal band) at noise levels $0.3$, $1$, $3$, and $6$, where the level is the standard deviation of the noise relative to that of the signal, and level $0.0$ denotes the noise-free input (Fig.~\ref{fig:mc_input_noise}); the reservoir is driven by the noisy input, the readout reconstructs the clean input delayed by $\tau$, $u(n-\tau)$.
At its best length scale, circulant RC retains a higher MC than both random matrices at all noise levels (Fig.~\ref{fig:mc_noise}), e.g., $254.8$ compared to $153.8$ (orthonormal) and $41.7$ (standard normal) at level $3$, and $250.0$ compared to $140.1$ and $37.1$ at level $6$.
With increasing noise, the optimal length scale shifts from $\beta\approx0.34$ to $\beta\approx0.22$, presumably because a narrower length scale suppresses more of the high-frequency noise.

\begin{figure*}[!t]
  \centering
  \captionsetup[subfigure]{aboveskip=4pt,belowskip=0pt}
  \begin{subfigure}[t]{0.32\textwidth}
    \centering
    \includegraphics[width=0.92\linewidth,trim=14.4bp 16bp 14.9bp 18bp,clip]{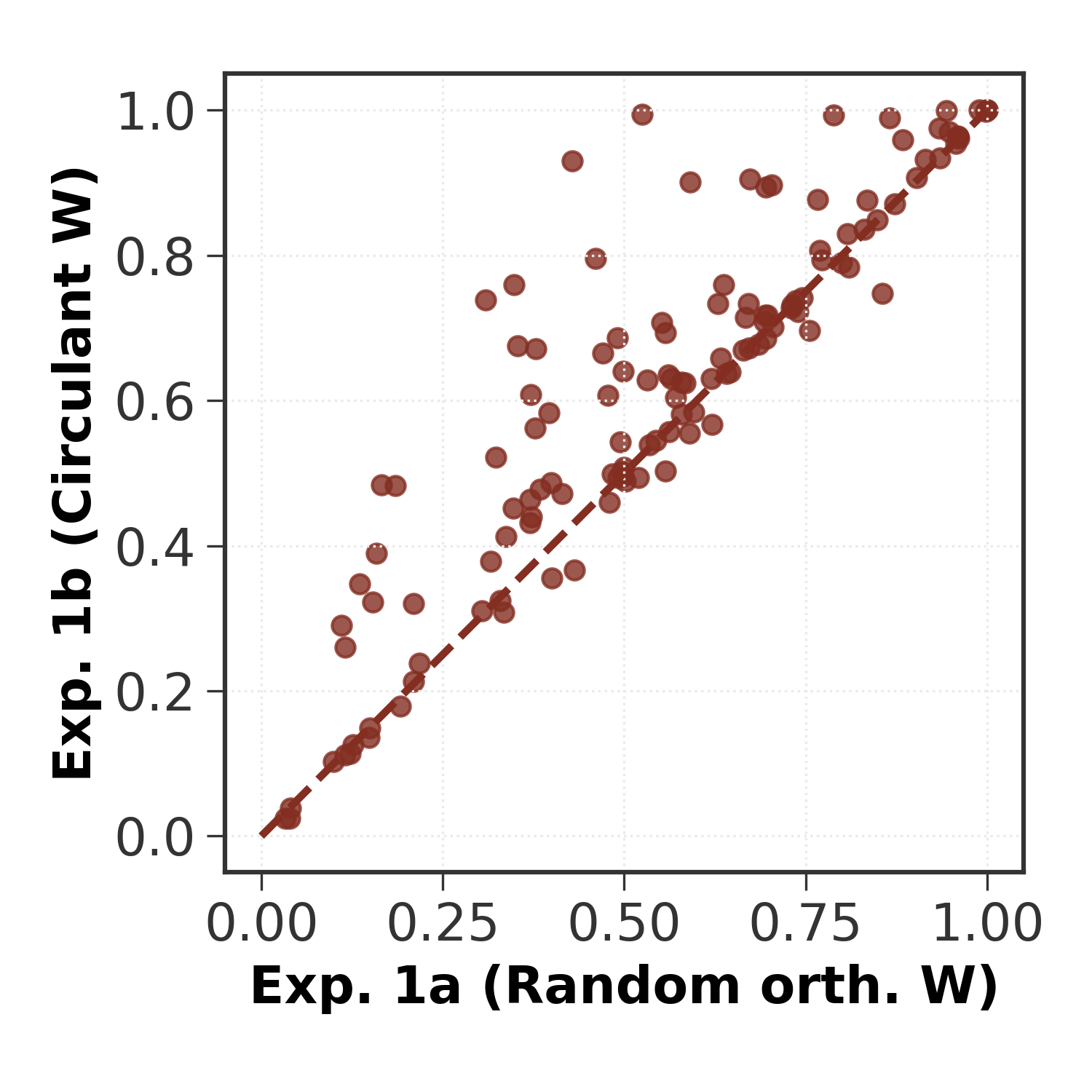}
    \caption{Exp.~1a vs.~1b: no leakage}
    \label{fig:exp1a_vs_1b}
  \end{subfigure}
  \hfill
  \begin{subfigure}[t]{0.32\textwidth}
    \centering
    \includegraphics[width=0.92\linewidth,trim=14.4bp 16bp 14.9bp 18bp,clip]{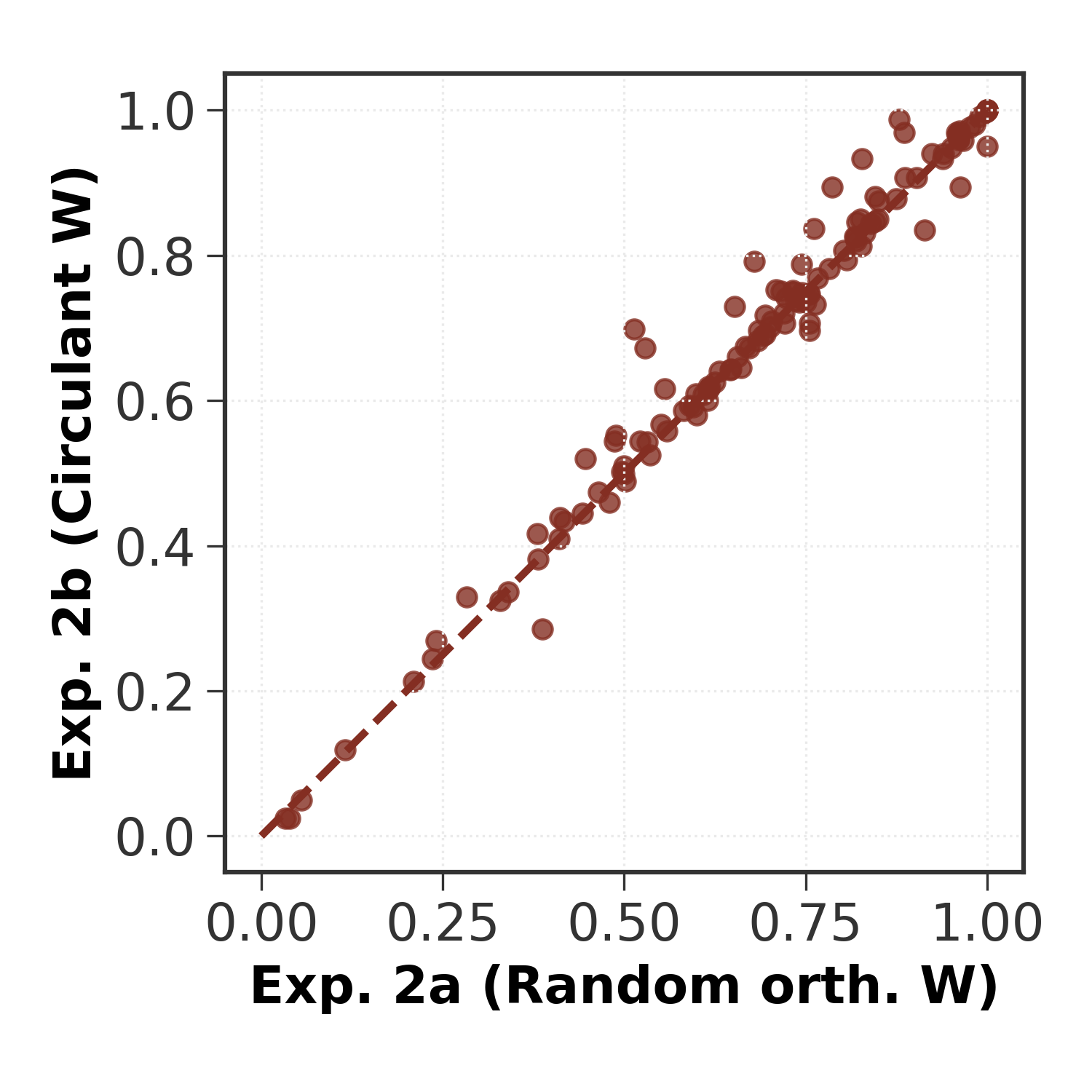}
    \caption{Exp.~2a vs.~2b: with leakage}
    \label{fig:exp2a_vs_2b}
  \end{subfigure}
  \hfill
  \begin{subfigure}[t]{0.32\textwidth}
    \centering
    \includegraphics[width=0.92\linewidth,trim=14.4bp 16bp 14.9bp 18bp,clip]{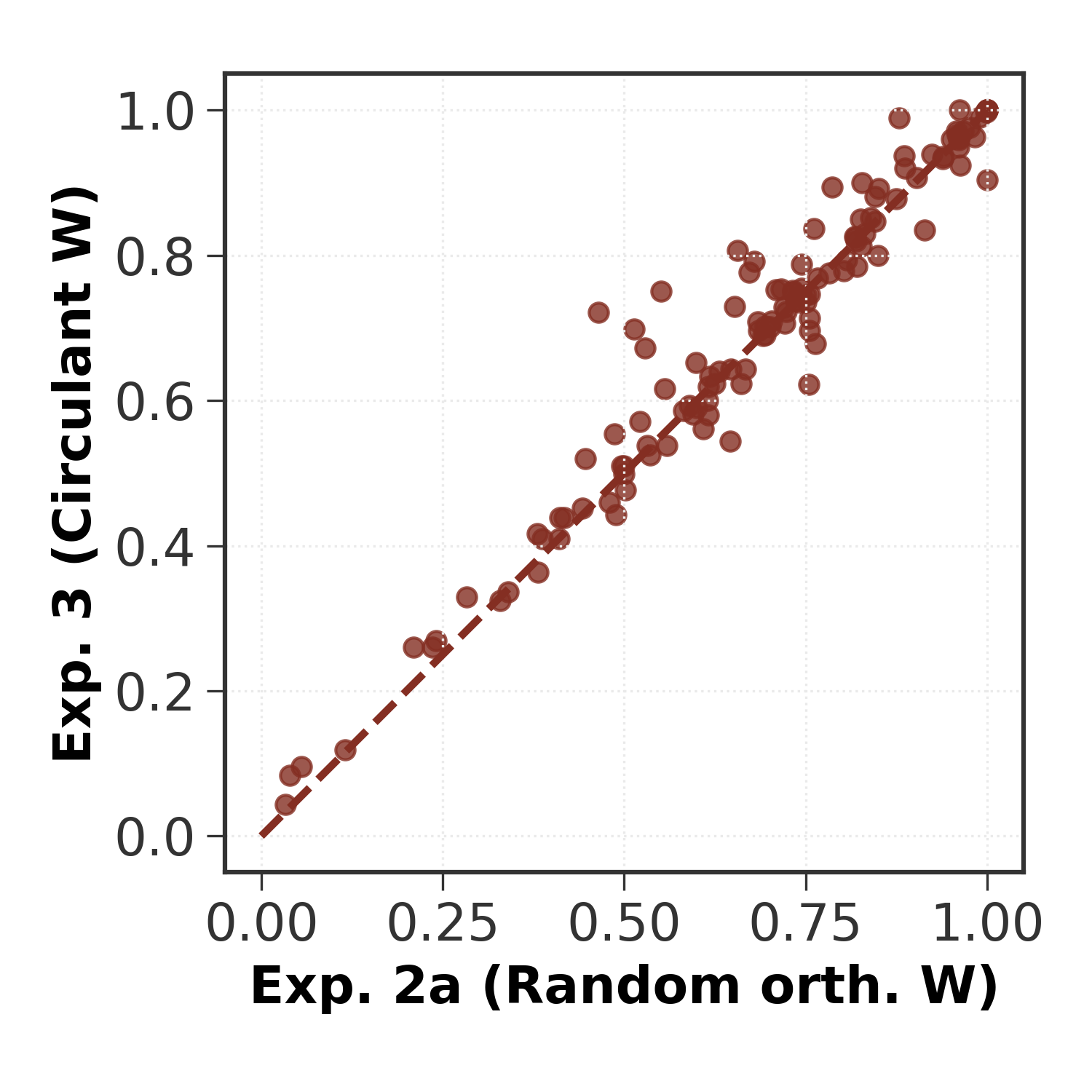}
    \caption{Exp.~2a vs.~3: joint optimization}
    \label{fig:exp2a_vs_3}
  \end{subfigure}
  \caption{Pair-wise comparison of random orthonormal and circulant $\mathbf{W}$ on the UCR archive; each point is one dataset, points above the diagonal favor circulant RC.
  The circulant matrix helps most without leakage (left). With leakage (center), the gain is smaller but consistent, and it is slightly larger when all hyperparameters are optimized jointly together with the length scale (right).}
  \label{fig:pairwise_comparisons}
\end{figure*}

\begin{table*}[!b]
\caption{Pair-wise comparison of reservoirs with random orthonormal and circulant $\mathbf{W}$ on the UCR archive ($128$ datasets). The circulant RC improves the mean accuracy in all three experiments; the largest gain is observed without leakage (Exp.~1). W/T/L: number of datasets on which circulant RC wins/ties/loses.}
\label{tab:summary_comparisons}
\centering
\resizebox{\textwidth}{!}{%
\begin{tabular}{llcccc}
\toprule
Random orthonormal matrix & Circulant matrix & Mean acc. (Rand.) & Mean acc. (Circ.) & $\Delta$ (Circ.$-$Rand.) & W/T/L \\
\midrule
Exp.~1a: Random orthonormal $\mathbf{W}$ [$\alpha=1$] & Exp.~1b: Circulant $\mathbf{W}$ [$\alpha=1$; $\beta$ opt.] & 0.549 & 0.618 & $+$0.069 & 87/5/36 \\
Exp.~2a: Random orthonormal $\mathbf{W}$ [$\alpha$ opt.] & Exp.~2b: Circulant $\mathbf{W}$ [$\alpha$ opt.; $\beta$ opt.] & 0.688 & 0.698 & $+$0.010 & 70/11/47 \\
Exp.~2a: Random orthonormal $\mathbf{W}$ [$\alpha$ opt.] & Exp.~3: Circulant $\mathbf{W}$ [joint opt.] & 0.688 & 0.701 & $+$0.013 & 75/6/47 \\
\bottomrule
\end{tabular}%
}
\end{table*}

\section{Experimental evaluation of circulant RC}
\label{sec:time:series}

In this section, we evaluate the proposed circulant RC on the UCR Time Series Classification Archive~\cite{Dau2019}, comprising $128$ datasets of univariate time series. The main objective is to investigate whether controlling the similarity between reservoir states through the length scale hyperparameter (cf. Fig.~\ref{fig:similarity_kernel_bandwidth}) improves classification performance compared to a random orthonormal recurrent matrix. We further investigate the interplay between the proposed length scale hyperparameter and leakage, which provides an alternative mechanism for controlling the temporal correlations between reservoir states.

\subsection{Data, pre-processing, and training}
\label{sec:data}

The datasets in the UCR archive vary in size, with training sets containing $16$ and $8926$ time series and a median training set size of $190$. For each dataset, the number of output neurons corresponds to the number of classes. The readout is trained using the endpoint approach~\cite{prater2017comparison}, i.e., only the reservoir state after the last time step of each time series is used for classification. The readout weights are obtained using the ridge regression classifier with regularization parameter $\lambda$. For each dataset, the test accuracy is averaged over ten independent reservoir initializations. All comparisons include $128$ datasets.

\subsection{Experimental Design}
\label{sec:exp_design}

The experiments compare RC with a random orthonormal matrix $\mathbf{W}$ against the proposed circulant RC that uses circulant recurrent matrix derived from fractional power encoding. The experiments vary in whether leakage is used and in how the hyperparameters of circulant RC are selected. Hyperparameters are selected separately for each UCR dataset, Section~\ref{sec:hparam_selection}. Below, we report three experiments.

\subsubsection{Exp. 1: Reservoirs without leakage} We first consider reservoirs without leakage ($\alpha=1$ in Eq.~(\ref{eq:esnres})). In Exp.~1a, we use the random orthonormal matrix $\mathbf{W}$ and optimize the input scale $\gamma$ and spectral radius $\rho$ via grid search, using the leave-one-out score of the ridge readout on the training data.

In Exp.~1b, the random orthonormal matrix is replaced by the circulant recurrent matrix. The values of $\gamma$ and $\rho$ are kept fixed to those selected in Exp.~1a, while only the length scale $\beta$ is optimized. Consequently, the comparison between Exp.~1a and Exp.~1b evaluates the effect of replacing the random orthonormal $\mathbf{W}$ by the circulant recurrent matrix with optimized length scale.

\subsubsection{Exp. 2: Leaky reservoirs} Exp.~2 follows the same procedure but includes leakage. In Exp.~2a, leakage $\alpha$ is optimized together with $\gamma$ and $\rho$ for the random orthonormal $\mathbf{W}$. In Exp.~2b, $\gamma$, $\rho$, and $\alpha$ are kept fixed to the values selected in Exp.~2a, while $\beta$ of the circulant matrix is optimized.

The leakage and length scale affect how the reservoir state changes over time via different mechanisms. Exp.~2 therefore investigates whether controlling the circulant recurrent matrix with $\beta$ provides additional benefits when $\alpha$ is already optimized.

\subsubsection{Exp. 3: Joint hyperparameter optimization} In Exp.~1b and Exp.~2b, circulant RC inherits its hyperparameters other than $\beta$ from the corresponding reservoir with random orthonormal $\mathbf{W}$. These values are not necessarily optimal once the circulant matrix is used. Exp.~3, thus, jointly optimizes $\gamma$, $\rho$, $\alpha$, and $\beta$ for circulant RC. We compare this model with the reservoir with random orthonormal $\mathbf{W}$ from Exp.~2a, for which $\gamma$, $\rho$, and $\alpha$ are jointly optimized.

Circulant RC introduces $\beta$ as an additional hyperparameter and, therefore, has a larger hyperparameter search space than the corresponding reservoir with random orthonormal $\mathbf{W}$. This should be taken into account when interpreting the comparisons.

\subsection{Hyperparameter optimization}
\label{sec:hparam_selection}

Hyperparameters are selected individually for each dataset by grid search on the training data only; the reservoir is fixed to $N=1000$ neurons. Each configuration is evaluated on ten independent reservoir initializations, and the configuration with the highest average leave-one-out validation score is selected. The regularization parameter $\lambda$ is not part of the grid but chosen by leave-one-out cross-validation of the ridge readout. For RC with random orthonormal $\mathbf{W}$, the grid covers $\gamma$, $\rho$, and $\alpha$; for circulant RC, $\beta$ is optimized either alone (Exp.~1b, 2b) or jointly with the others (Exp.~3). The selected configuration is evaluated on the predefined UCR test set.

\begin{figure}[t]
  \centering
  \includegraphics[width=\linewidth]{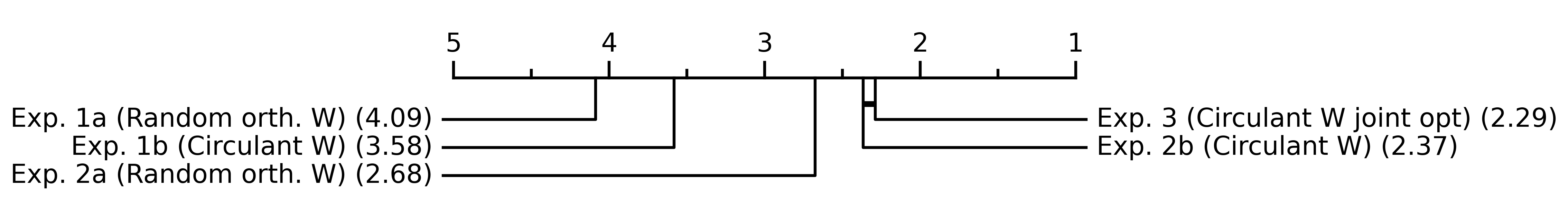}
  \caption{Critical difference diagram of average ranks across $128$ UCR datasets (lower is better). Variants not significantly different (Wilcoxon signed-rank tests with Holm correction, level $0.05$) would share a bar; here, Exp.~3 does not differ significantly from Exp.~2b, all other pairs do.}
  \label{fig:cd_diagram}
\end{figure}

\subsection{Results}
\label{sec:results}

\subsubsection{Pair-wise comparisons}
Fig.~\ref{fig:pairwise_comparisons} and Table~\ref{tab:summary_comparisons} summarize the pair-wise comparisons. Without leakage (Exp.~1), replacing the random orthonormal matrix by the circulant one increases the mean accuracy by $0.069$, from $0.549$ to $0.618$. Circulant RC performs better on $87$ and is worse on $36$ of the $128$ datasets. This improvement is obtained solely by optimizing the length scale hyperparameter $\beta$, while all other hyperparameters are kept fixed.

Once the leakage is optimized (Exp.~2), the improvement of circulant RC is smaller, increasing the mean accuracy from $0.688$ to $0.698$ ($+0.010$). This suggests that leakage and length scale partly overlap in how they affect the temporal correlations between reservoir states. However, when all hyperparameters of circulant RC are optimized jointly (Exp.~3), the mean accuracy increases to $0.701$, corresponding to an improvement of $0.013$ over the leaky reservoir with random orthonormal $\mathbf{W}$. Joint optimization of the hyperparameters thus yields only a marginal and statistically non-significant improvement over Exp.~2b.

\subsubsection{Statistical analysis} To jointly compare all five variants, Fig.~\ref{fig:cd_diagram} shows their average ranks over the $128$ datasets. As in~\cite{Demsar2006,IsmailFawaz2019}, we apply the Friedman test followed by pair-wise Wilcoxon signed-rank tests with Holm correction~\cite{Benavoli2016}. The jointly optimized circulant RC (Exp.~3) obtains the best average rank ($2.29$), followed by the leaky circulant RC (Exp.~2b, $2.37$) and the leaky reservoir with random orthonormal $\mathbf{W}$ (Exp.~2a, $2.68$). Without leakage, circulant RC (Exp.~1b, $3.58$) also ranks higher than the reservoir with random orthonormal $\mathbf{W}$ (Exp.~1a, $4.09$). All pair-wise differences are significant at the $0.05$ level after Holm correction, except between Exp.~3 and Exp.~2b. Thus, circulant RC significantly improves over its corresponding counterparts with random orthonormal matrix both with and without leakage, while the joint hyperparameter optimization yields no statistically significant improvement.

\section{Conclusion}

In this brief, we investigated whether random recurrent matrices in reservoir computing can benefit from additional structure. Inspired by fractional power encoding from hyperdimensional computing, we represented it as a circulant matrix, defining structured, random connectivity without altering the reservoir update. The design introduces one additional hyperparameter, the length scale, which controls how rapidly the similarity between reservoir states of nearby time steps decays. Circulant reservoir computing achieved higher memory capacity for band-limited inputs and, on the UCR archive, the best classification performance when all hyperparameters were jointly optimized. We anticipate that it will provide a practical approach to more expressive reservoirs and inspire further work on the interplay between structure and randomness in recurrent neural networks.

\bibliographystyle{IEEEtran} 
\balance
\bibliography{references}

\clearpage 
\setcounter{page}{1}

\setcounter{section}{0}
\setcounter{equation}{0}
\setcounter{figure}{0}
\setcounter{table}{0}
\makeatletter
\renewcommand{\thesection}{S.\Roman{section}}
\renewcommand{\theequation}{S.\arabic{equation}}
\renewcommand{\thefigure}{S.\arabic{figure}}
\renewcommand{\thetable}{S.\arabic{table}}
\makeatother
%% Prefix a "S" to all equations, figures, tables and reset the counter %%

\onecolumn

\begin{center}
    {\LARGE\bfseries Supplementary Material\par}
\end{center}

\section{Hyperparameters and Search Grid}
\label{sec:supp_hparams}

\subsection{Fixed settings}

\noindent For results reported in Section~\ref{sec:time:series}, all reservoirs share the settings in Table~\ref{tab:fixed_settings}; only the recurrent matrix and the hyperparameters of Table~\ref{tab:hparam_grid} differ between the compared architectures.

\begin{table}[h]
\centering
\caption{Fixed settings of all reservoir models.}
\label{tab:fixed_settings}
\small
\renewcommand{\arraystretch}{1.2}
\begin{tabular}{@{}l p{0.68\linewidth}@{}}
\toprule
Reservoir size & $N=1000$ neurons \\
Activation & $\tanh$, no bias; update as in Eq.~(\ref{eq:esnres}), main text \\
Input matrix & $\mathbf{W}^{\mathrm{in}}$ with i.i.d.\ Gaussian entries (standard deviation $\gamma$), drawn for every initialization \\
Recurrent matrix & Random orthonormal RC: $\mathbf{W}$ is a random orthonormal matrix scaled by $\rho$. \newline Circulant RC: $\mathbf{W}=\mathbf{C}$ with values $e^{\mathrm{i}\beta\omega}$, $\omega\sim\mathcal{U}(-\pi,\pi)$, scaled by $\rho$, applied via the FFT \\
Readout & Ridge regression classifier on the last reservoir state (endpoint approach) \\
Regularization parameter $\lambda$ & Selected by leave-one-out cross-validation from $10$ logarithmically spaced values in $[10^{-3},10^{3}]$; not part of the grid \\
\bottomrule
\end{tabular}
\end{table}

\subsection{Searched hyperparameters and grids}

\begin{table}[h]
\centering
\caption{Searched hyperparameters and their grids.}
\label{tab:hparam_grid}
\small
\renewcommand{\arraystretch}{1.2}
\begin{tabular}{@{}c p{0.37\linewidth} l@{}}
\toprule
 & Role & Grid \\
\midrule
$\gamma$ & Input scaling factor & $\{0.15,0.30,0.45,0.60,0.75,1.00\}$ \\
$\rho$ & Spectral radius& $\{0.1,0.4,0.7,1.0\}$ \\
$\alpha$ & Leakage; $\alpha=1$ means no leakage & $\{0.15,0.30,0.45,0.60,0.75,1.00\}$ \\
$\beta$ & length scale; $\beta\gtrsim1$ behaves like a random matrix & $\{2^{-12},2^{-10},\dots,2^{0}\}$ \\
\bottomrule
\end{tabular}
\end{table}

\paragraph*{Spacing} $\gamma$ and $\alpha$ are equally spaced. $\beta$ is spaced logarithmically since it acts multiplicatively in the kernel width, and larger values are not needed because $\beta\gtrsim1$ already corresponds to an unstructured random matrix. $\rho$ uses only four values, because in preliminary runs coarser or finer $\rho$-grids does not changed the mean accuracy, while every additional value increases the grid search cost.

\subsection{Selection procedure}

Table~\ref{tab:exp_search} shows what is searched in each experiment. The procedure is identical for all datasets:

\begin{enumerate}
\item \emph{Score each configuration.} For every configuration of the grid, ten reservoir networks (seeds $0$--$9$) are fitted on the training set. Each is scored by the leave-one-out score of the ridge classifier (\texttt{RidgeClassifierCV} of scikit-learn): labels are encoded as $\pm1$, the leave-one-out predictions of all training samples are obtained in closed form without refitting, and the score is the negative mean squared leave-one-out error at the best $\lambda$.
\item \emph{Aggregate.} The scores are summed over the ten seeds; the configuration with the highest sum is selected. The test set is not used.
\item \emph{Two-stage search (Exp.~1b, 2b).} The values of $\gamma$, $\rho$ (and $\alpha$) are taken from the selected configuration of Exp.~1a (2a); then only $\beta$ is selected from its grid with the same score. Exp.~3 searches the full grid of all four hyperparameters at once.
\item \emph{Evaluate.} The selected configuration is evaluated on ten \emph{different} initializations (seeds $10$--$19$) with the predefined UCR train/test split. The reported accuracy is the mean over these initializations. Selection and evaluation seeds are disjoint, so a configuration cannot benefit from a lucky initialization.
\end{enumerate}

\begin{table}[h]
\centering
\caption{Search per experiment and number of configurations per dataset (each evaluated on ten initializations).}
\label{tab:exp_search}
\small
\renewcommand{\arraystretch}{1.2}
\begin{tabular}{@{}l l l r@{}}
\toprule
Exp. & Recurrent matrix & Searched (inherited) & Configurations \\
\midrule
1a & Random orthonormal & $\gamma,\rho$ ($\alpha=1$) & $24$ \\
1b & Circulant & $\beta$ ($\gamma,\rho$ from 1a, $\alpha=1$) & $7$ \\
2a & Random orthonormal & $\gamma,\rho,\alpha$ & $144$ \\
2b & Circulant & $\beta$ ($\gamma,\rho,\alpha$ from 2a) & $7$ \\
3 & Circulant & $\gamma,\rho,\alpha,\beta$ & $1008$ \\
\bottomrule
\end{tabular}
\end{table}

\section{Temporal Similarity under Leakage}
\label{sec:supp_leakage}

\begin{figure}[h]
    \centering
    \includegraphics[width=0.8\linewidth]{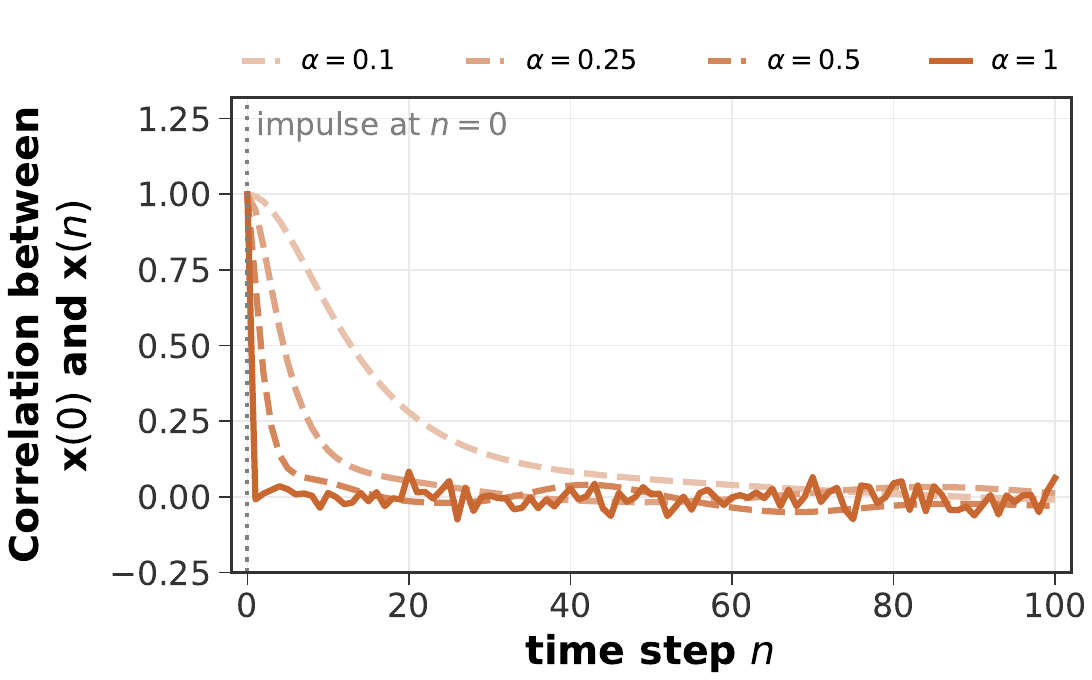}
  \caption{Pearson correlation between the reservoir state $\mathbf{x}(0)$ directly after an impulse at $n=0$ and the subsequent states $\mathbf{x}(n)$ (no further input). Random $\mathbf{W}$ with leakage $\alpha$ (for a linear reservoir equivalent to the transition matrix $\alpha\mathbf{W}+(1-\alpha)\mathbf{I}$): a smaller $\alpha$ also slows down the decay, but without specific shape or cycles.
  }
  \label{fig:similarity_kernel_leakage}
\end{figure}

\noindent
Fig.~\ref{fig:similarity_kernel_leakage} shows the temporal similarity of the reservoir states for a random $\mathbf{W}$ with leakage $\alpha$, analogous to Fig.~\ref{fig:similarity_kernel_bandwidth} for the circulant $\mathbf{W}$.

\noindent 
In the case of a linear reservoir, the effective recurrent transition matrix is $(1-\alpha)\mathbf{I}+\alpha\rho\mathbf{W}$, so the decay of the correlation has a fixed, approximately exponential shape $\propto(1-\alpha)^n$ with $\alpha$ as the only free parameter. In circulant RC without leakage, the temporal similarity is instead determined by the kernel induced by the angular frequency distribution, $p(\omega)$ evaluated at $n\beta$. In addition to its width $\beta$, the choice of $p(\omega)$ (e.g., uniform: sinc, Gaussian: Gaussian, Cauchy: exponential) thus offers a flexible choice of the temporal kernel.

\end{document}